    \documentclass[10pt,twocolumn,letterpaper]{article}
    \usepackage{cvpr2027}
    \usepackage[T1]{fontenc}
    \usepackage{tabularx,mathtools,microtype,tikz,cuted}
    \usepackage{graphicx}
    \usepackage{fontawesome5}
    \usetikzlibrary{arrows.meta,calc,positioning}
    \definecolor{cvprblue}{rgb}{0.21,0.49,0.74}
    \usepackage[pagebackref,breaklinks,colorlinks,allcolors=cvprblue]{hyperref}
    \def\confName{CVPR}
    \def\confYear{2027}
    
    \newcommand{\pendingfigure}[3]{%
      \IfFileExists{#1}{\includegraphics[width=\linewidth,height=#2,keepaspectratio]{#1}}%
      {\fbox{\parbox[c][#2][c]{.96\linewidth}{\centering\sffamily
      \textbf{#3}\\[5pt]\small Final experimental asset pending\\[3pt]
      \texttt{\detokenize{#1}}}}}}
    
    \title{CoMeT-VLA: Towards Compact Driving Decisions through Trajectory Feedback}
    \author{
        Haonan Zhang$^{1,2,*}$ \quad
        Yipeng Zhu$^{2,*}$ \quad
        Yuedong Fang$^{2}$ \quad
        Chengyang Li$^{2}$ \quad
        Xiaolong Wang$^{2,\text{\faEnvelope}}$ \\[0.6em]
        {\footnotesize $^{1}$The School of Data Science, The Chinese University of Hong Kong, Shenzhen, China} \\
        {\footnotesize $^{2}$Institute of Media Technology and Experience Design, Huawei, China}
    }
    
\begin{document}
    \maketitle

    \begingroup
    \renewcommand{\thefootnote}{*}
    \footnotetext{Equal contribution.}
    
    \renewcommand{\thefootnote}{\faEnvelope}
    \footnotetext{Corresponding author :
    \texttt{wangxiaolong26@huawei.com}.}
    \endgroup
    
    \begin{abstract}
    Driving vision--language--action (VLA) models generate language descriptions to guide trajectory prediction, yet detailed reasoning does not necessarily lead to better performance. We present CoMeT-VLA, an offline trajectory-feedback post-training framework that optimizes the upstream language policy while keeping the trajectory decoder frozen. Starting from a policy trained with three levels of linguistic granularity---Meta-only, Meta-effect, and Full---we evaluate multiple language candidates based on their trajectories. Candidate-level rewards jointly capture two complementary criteria: motion quality and maneuver--motion consistency. We further optimize the language policy with GRPO, without explicitly penalizing response length. On PAI, CoMeT-VLA reduces MeanADE by 9.9\% compared to Alpamayo base model. On AlpaSim, it improves the scene score from 0.456 to 0.485 and the pass rate from 50.1\% to 59.2\% compared with the base. Notably, we found that the trajectory feedback leads the policy to produce Meta-only decisions for all evaluated PAI samples, achieving a 4.56$\times$ inference speedup over its w/o RL counterpart.
    \end{abstract}
    

    \section{Introduction}
    
    Driving vision--language--action (VLA) models increasingly use language to bridge scene understanding and trajectory generation~\cite{orion,alpamayo,simlingo}. Such language decisions may specify a maneuver, describe its expected effect, or explain the surrounding environment. These forms of language carry different kinds of information, yet finer linguistic granularity does not necessarily translate into better motion, particularly when the decoder also receives visual context. This raises a central question: \emph{What information should a natural-language description of a driving decision include to help the decoder generate higher-quality trajectories?}

    \begin{figure}[t]
        \centering
        \includegraphics[width=0.47\textwidth]{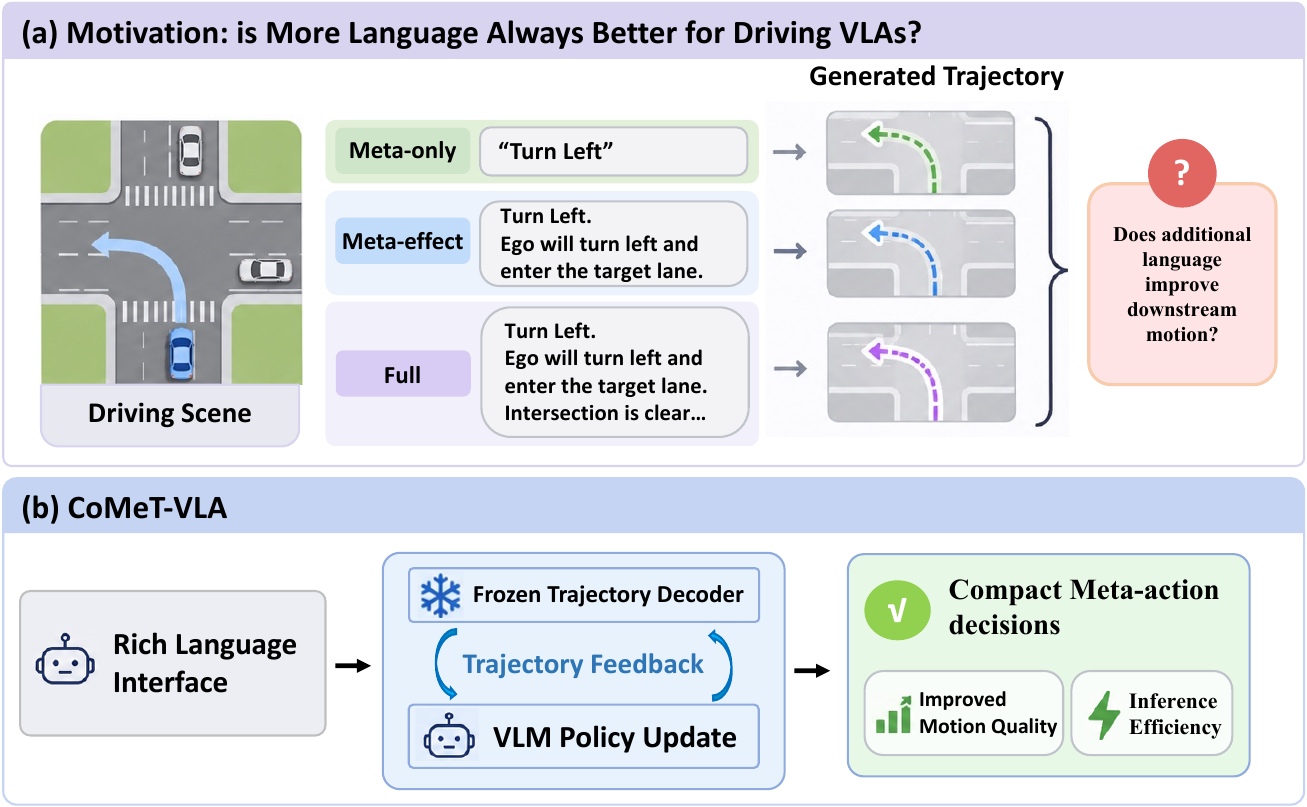}
        \caption{
          Detailed explanation does not necessarily improve downstream motion under a fixed trajectory decoder. CoMeT-VLA evaluates candidate decisions based on motion quality and maneuver--motion consistency, encouraging compact driving decisions that preserve essential maneuver intent with high-quality trajectories.
        }
        \label{fig:motivation}
      \end{figure}

    Recent research has explored different approaches to improving the efficiency and effectiveness of language-based driving policies. One line of work adapts reasoning depth or response complexity to driving conditions and task requirements~\cite{autovla,adathinkdrive,blue2026,carvla}. Another investigates compact or alternative intermediate representations, including executable and latent reasoning representations~\cite{xcot2026,lcdrive2026,colavla2026}. Meanwhile, trajectory- and action-grounded feedback has been incorporated into the optimization of driving reasoning and policies~\cite{alpamayo,workdrive,autodriver2}. Together, these studies highlight the importance of connecting language reasoning with downstream driving behavior. Our work takes a complementary approach: rather than introducing a new reasoning representation or modifying the trajectory generator, we optimize the existing natural-language decision interface according to its downstream effects on motion. By keeping the trajectory decoder fixed, we establish a common execution mechanism for comparing alternative language decisions under the same driving context.
    
    However, a driving policy may state one maneuver yet predict a trajectory that executes another. DriveMA~\cite{drivema} explores verifiable meta-actions to align declared maneuvers with predicted trajectories. Building on this idea, we extend maneuver--motion evaluation to natural-language driving decisions at different levels of linguistic granularity. Specifically, we consider two complementary criteria: \emph{motion quality}, which assesses the accuracy and driving feasibility of generated trajectories, and \emph{maneuver--motion consistency}, which measures whether the lateral motion of a trajectory agrees with the declared maneuver.
    
    Motivated by these considerations, we present \emph{CoMeT-VLA}, an offline trajectory-feedback post-training framework that optimizes the upstream language policy while keeping the flow-matching trajectory decoder frozen. We first use supervised fine-tuning (SFT) to train a single vision-language model (VLM) policy to produce three levels of driving decisions at different linguistic granularities---Meta-only, Meta-effect, and Full. For each driving context, multiple language candidates are sampled and evaluated through corresponding trajectories generated by the frozen decoder under shared sampling noise. Candidate-level rewards combine four components: trajectory accuracy, collision-related penalties, bounded forward-speed feedback, and maneuver--motion consistency. We then use group relative policy optimization (GRPO) to refine the upstream language policy without explicitly penalizing response length or prescribing a specific output format.
    
    Extensive evaluations on PAI~\cite{physicalaiav} and AlpaSim~\cite{alpasim} demonstrate improvements in both open-loop and closed-loop driving tests. On PAI, CoMeT-VLA reduces MeanADE by 9.9\% relative to Alpamayo 1.5~\cite{alpamayo15}. On AlpaSim, it improves scene score from 0.456 to 0.485 and pass rate from 50.1\% to 59.2\%. Notably, the optimized policy produces Meta-only outputs for all evaluated PAI samples without explicit length regularization, achieving a 4.56$\times$ inference speedup over the w/o RL variant.
    
    
    

    Our contributions are summarized as follows:
    \begin{enumerate}
        \item \textbf{We introduce hierarchical driving-language supervision.}
        Three levels of driving decisions---Meta-only, Meta-effect, and Full---are derived from shared, trajectory-anchored CoC annotations. By varying linguistic granularity while preserving maneuver intent, they provide consistent supervision for refining language-conditioned driving policies.
    
        \item \textbf{We propose a trajectory-feedback framework for language-policy optimization.}
        CoMeT-VLA evaluates multiple language candidates through repeated trajectories generated by a frozen flow-matching decoder under shared sampling noise. Candidate-level rewards incorporate trajectory accuracy, collision-related penalties, bounded forward-speed feedback, and maneuver--motion consistency to optimize the upstream VLM without explicit length penalties.
    
        \item \textbf{We demonstrate compact language decisions and improved inference efficiency.}
        Extensive experiments demonstrate improved open-loop trajectory prediction and closed-loop driving performance. Notably, trajectory-feedback post-training increases the policy's preference for Meta-only outputs, achieving a $4.56\times$ inference speedup over the w/o RL variant, while revealing trade-offs between driving progress and safety-related metrics.
        
    \end{enumerate}

\section{Related Work}
    \noindent\textbf{Driving Language Interfaces and Reasoning Granularity.}
    Driving VLA models increasingly connect language-based scene understanding and reasoning with trajectory generation~\cite{drivelm,drivevlm,emma,simlingo,orion,alpamayo}. Recent work explores different levels of reasoning to balance decision quality and efficiency. AutoVLA and AdaThinkDrive adapt reasoning modes to driving demands, while BLUE and CAR-VLA adjust reasoning based on task requirements, scene complexity, or risk~\cite{autovla,adathinkdrive,blue2026,carvla}. Other approaches investigate alternative reasoning representations, including the latent representations of LCDrive and ColaVLA and the compact executable tokens of XCoT-VLA~\cite{lcdrive2026,colavla2026,xcot2026}. Building on these efforts, we organize language decisions into three levels of linguistic granularity---Meta-only, Meta-effect, and Full---derived from a shared driving intent. This provides a consistent basis for studying how much explanatory information is useful for downstream motion generation.

    \noindent\textbf{Trajectory-Grounded Policy Optimization.}
    Trajectory- and action-based feedback has been widely explored for improving driving policies. Alpamayo-R1 combines rewards for reasoning quality and trajectory quality, while AutoDrive-R$^2$ incorporates spatial alignment, vehicle dynamics, and temporal smoothness into reinforcement learning~\cite{alpamayo,autodriver2}. DriveDPO learns from trajectory-level safety preferences, whereas WorkDrive uses maneuver--trajectory consistency to align language reasoning with predicted motion~\cite{drivedpo,workdrive}. Beyond autonomous driving, Flow-GRPO applies reinforcement learning directly to flow-matching generators~\cite{flowgrpo}. In contrast, we keep the trajectory decoder frozen and use downstream motion feedback to optimize the upstream language policy. Multiple trajectories are evaluated for each language candidate, with motion quality and maneuver--motion consistency jointly guiding relative policy updates.

    \noindent\textbf{Task Relevance and Language--Action Alignment.}
    The information bottleneck and task-aware compression provide a broader perspective on retaining information relevant to downstream prediction~\cite{tishby1999ib,dubois2021lossy}. In driving VLAs, evaluating language also requires examining its relationship with generated actions. VLADriveBench studies reasoning--action alignment through observational metrics and intervention-based evaluation~\cite{vladrivebench2026}, while \emph{Measuring the Reasoning--Action Coupling}
    investigates how changes to language and visual inputs affect driving behavior~\cite{manalu2026coupling}. These studies highlight the distinction between consistency with predicted motion and the extent to which language influences driving behavior. We follow this task-grounded perspective, using trajectory quality and maneuver–motion consistency to refine the language interface while exploring the emergence of compact driving decisions.

\section{Method}
    \label{sec:method}

\subsection{Problem Formulation}
\label{sec:problem}

Given a driving context $x$, we denote the upstream VLM policy by $\pi_\theta(y\mid x)$,
where $y$ is a sampled language decision. The SFT-initialized policy supports three driving decisions—Meta-only, Meta-effect, and Full—that represent increasing levels of linguistic detail. These formats are constructed from a common Meta-action, progressively incorporating expected effects and scene-level explanations. Let $a(y)$ denote the declared lateral maneuver extracted from a valid response.

    \begin{figure*}[t]
        \centering
        \includegraphics[width=0.8\textwidth]{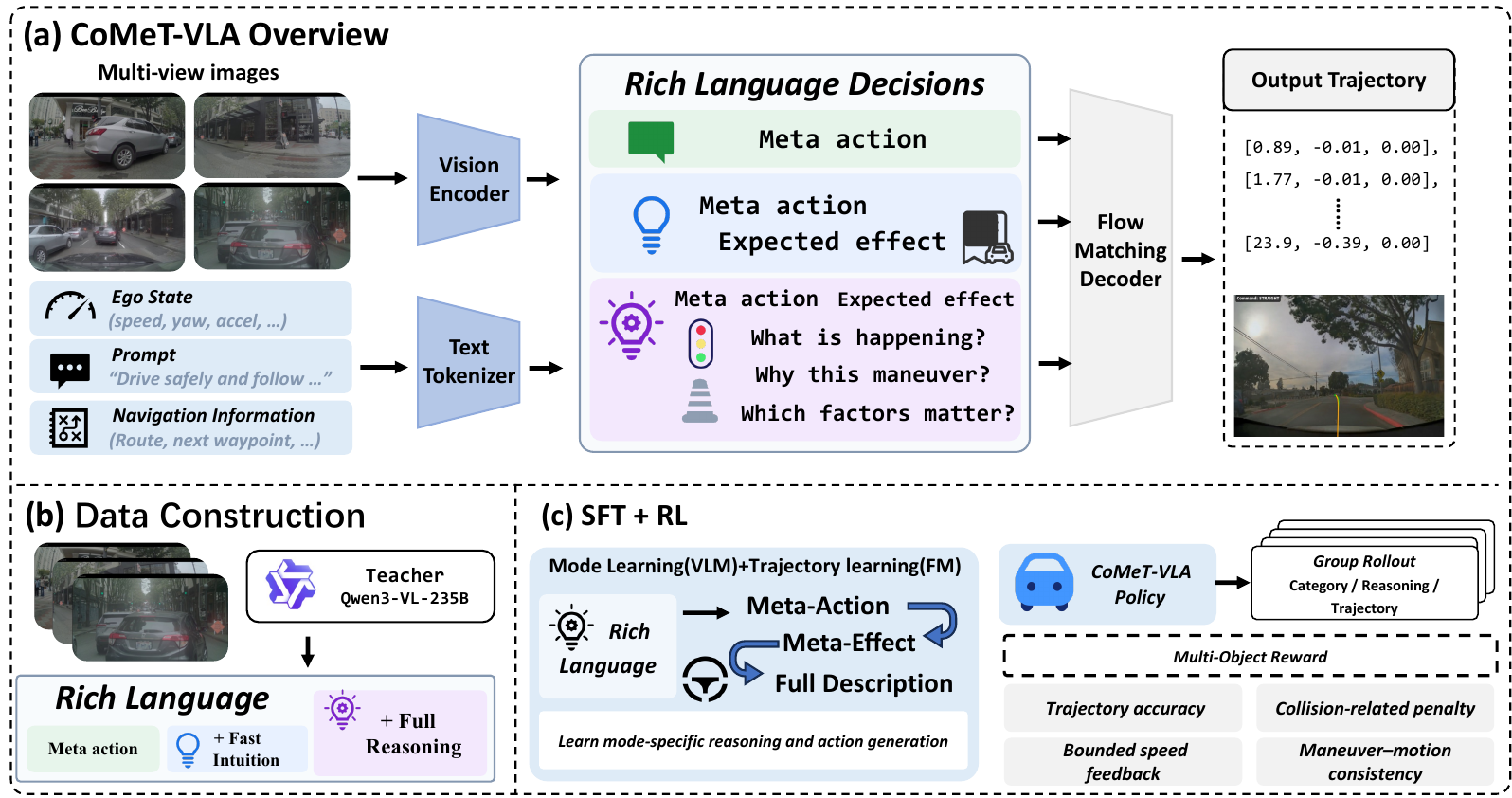}
        \caption{
        Overview of CoMeT-VLA. For each driving context,
        an SFT-initialized VLM samples driving decisions
        at different levels of linguistic granularity. The flow-matching decoder generates multiple trajectories for each candidate using matched sampling noise. Candidate-level rewards provide within-context
        relative feedback to update only the upstream language policy.
        }
        \label{fig:method_overview}
      \end{figure*}

Each language decision $y$ induces conditioning representations $c_\theta(x,y)$ from the corresponding VLM rollout, including hidden-state and key--value (KV) cache features. The language-conditioned trajectory generation process is formulated as
\begin{equation}
\begin{aligned}
    y &\sim \pi_\theta(\cdot\mid x),\\
    c &= c_\theta(x,y),\\
    \tau &= F_\phi(c;\epsilon),
\end{aligned}
\label{eq:policy_factorization}
\end{equation}
where $F_\phi$ denotes the pretrained flow-matching trajectory decoder and $\epsilon$ represents its sampling randomness. During post-training, the decoder parameters $\phi$ remain frozen, while the upstream VLM parameters $\theta$ are optimized.

Let $z$ contain the reference future and available annotations for a logged context. The downstream utility of a language decision is defined through its induced trajectories:
\begin{equation}
Q_{\theta,\phi}(x,z,y)
=
\mathbb{E}_{\boldsymbol{\epsilon}}
\left[
    \mathcal{R}_M(x,z,y;\boldsymbol{\epsilon})
\right],
\label{eq:language_utility}
\end{equation}
where $\boldsymbol{\epsilon}=(\epsilon_1,\ldots,\epsilon_M)$ represents the trajectory sampling randomness and $\mathcal{R}_M$ denotes the candidate-level reward combining motion quality and maneuver–motion consistency. In practice, this expected utility is
estimated from finitely sampled trajectories to obtain candidate-level rewards. The reference information $z$ is used exclusively for offline reward computation. Policy refinement is performed through within-context relative optimization with clipping and KL regularization against a periodically updated reference policy, as detailed in Sec.~\ref{sec:relative_optimization}.

\subsection{Language Supervision and Candidate Evaluation}
    \label{sec:candidate_eval}

    Building on the Chain of Causation (CoC) autolabeling pipeline of Alpamayo-R1~\cite{alpamayo}, we first extract high-level Meta-actions from recorded ego trajectories. These actions, together with visual observations, are provided to a Qwen3-VL-235B teacher to generate structured descriptions of ego behavior, relevant scene factors, and driving rationale. Rather than independently generating supervision at different levels of detail, a deterministic, rule-based transformation derives three nested formats from each rich annotation: \emph{Meta-only} retains the structured Meta-action; \emph{Meta-effect} additionally includes its expected effect on ego behavior; and \emph{Full} preserves the complete description with scene factors and causal reasoning. By construction, all three formats share the same underlying maneuver while differing in linguistic detail. The resulting multi-level supervision enables a single VLM policy to express driving decisions at varying levels of detail before trajectory-feedback post-training.

    For each driving context $x$, the SFT-initialized policy samples $K=6$ language candidates $\{y_i\}_{i=1}^{K}$. Candidates are sampled naturally from the policy, without enforcing a fixed allocation among Meta-only, Meta-effect, and Full formats. They may therefore differ in maneuver intent, driving decision format, and explanatory detail.
    
    Each candidate is associated with the conditioning representations from its corresponding VLM rollout, denoted by $c_i=c_\theta(x,y_i)$. The frozen flow-matching decoder generates $M=6$ stochastic trajectories for each candidate:
    \begin{equation}
        \tau_{i,m}=F_\phi(c_i;\epsilon_m),
        \quad
        i=1,\ldots,K,\quad m=1,\ldots,M,
        \label{eq:nested_sampling}
    \end{equation}
    where $\epsilon_m$ denotes the decoder sampling randomness. Within each context, all candidates share the same noise bank $\{\epsilon_m\}_{m=1}^{M}$. This common-random-numbers strategy enables paired evaluations under matched decoder randomness~\cite{glasserman1992crn}, making candidate comparisons less dependent on independent sampling noise.
    
    The resulting $K\times M$ trajectories form a two-level evaluation process: language sampling explores alternative driving decisions, while repeated trajectory sampling evaluates their induced motion. Trajectory statistics are aggregated by arithmetic mean across the $M$ samples before being combined into a candidate-level reward $\widehat R_i$ (Sec.~\ref{sec:reward}). Each language candidate receives a single reward and a corresponding within-context relative advantage for policy optimization (Sec.~\ref{sec:relative_optimization}).


    \subsection{Trajectory-Grounded Reward}
    \label{sec:reward}
    
    To assess the downstream value of each language decision, CoMeT-VLA combines four candidate-level reward components: trajectory accuracy, collision avoidance, bounded forward-speed feedback, and maneuver--motion consistency. The reward is computed from the generated trajectories, the reference future $\tau^*$, and available offline annotations.
    
    \paragraph{Trajectory accuracy.}
    The displacement error of each sampled trajectory is measured against the reference future:
    \begin{equation}
        d_{i,m}=\frac{1}{T}\sum_{t=1}^{T}
        \left\|\tau_{i,m,t}^{xy}-\tau_t^{*xy}\right\|_2,
        \label{eq:train_disp_error}
    \end{equation}
    where $T$ is the number of predicted trajectory points. Averaging over the $M$ samples gives the candidate-level error and its bounded accuracy reward:

    \begin{equation}
        \widetilde d_i=\frac{1}{M}\sum_{m=1}^{M}d_{i,m},
        \qquad
        r_i^{\rm acc}
        =-\frac{\widetilde d_i}{\widetilde d_i+\kappa_{\rm acc}}.
        \label{eq:reward_accuracy}
    \end{equation}

    where $\kappa_{\rm acc}>0$ is a trajectory-error scaling
    parameter that controls the sensitivity of the bounded
    accuracy reward to displacement errors.

    \paragraph{Collision-related penalty.}
    For each generated trajectory, $b_{i,m}\in\{0,1\}$ indicates a collision with an annotated obstacle. The candidate-level penalty is
    \begin{equation}
        p_i^{\rm col}=
        \begin{cases}
            \dfrac{0.25}{M}\displaystyle\sum_{m=1}^{M}b_{i,m},
            & \text{if annotations are available},\\
            0, & \text{otherwise}.
        \end{cases}
        \label{eq:reward_collision}
    \end{equation}
    The penalty is disabled when obstacle annotations are unavailable.
    
    \paragraph{Bounded speed feedback.}
    To encourage forward motion, the nonnegative forward speed $v_{i,m}$ is estimated from each generated trajectory, including the segment from the current ego position to the first predicted point. Let $\overline v_i=M^{-1}\sum_m v_{i,m}$. The reference speed $v_{\rm ref}$ is obtained from the logged future, with fallback to the current ego speed and a dataset-level reference when necessary. The speed score is
    \begin{equation}
        s_i=
        \begin{cases}
            1, & v_{\rm ref}\leq\epsilon_v,\\
            \operatorname{clip}\left(
            \dfrac{\overline v_i}{v_{\rm ref}+\epsilon_v},0,1
            \right), & \text{otherwise},
        \end{cases}
        \label{eq:reward_speed_score}
    \end{equation}
    where $\epsilon_v=10^{-3}$ and $r_i^{\rm spd}=0.25s_i$. This provides a bounded forward-speed incentive rather than symmetric speed tracking. For near-zero reference speeds, the term becomes constant across candidates and provides no candidate-specific speed preference.

    \begin{table*}[t]
    \centering
    \caption{
    Open-loop trajectory prediction on PAI under a unified
    evaluation protocol. All baseline results are obtained
    from our evaluation of publicly released checkpoints.
    MeanADE and MeanFDE are reported in meters (lower is
    better). Maneuver--motion consistency is reported for
    the CoMeT-VLA variants.
    }
    \label{tab:planning_main}
    \vspace{3pt}
    {\footnotesize
    \setlength{\tabcolsep}{3.2pt}
    \renewcommand{\arraystretch}{1.20}
    \begin{tabular*}{0.9\textwidth}{@{\extracolsep{\fill}}l*{9}{c}@{}}
    \toprule
    & \multicolumn{4}{c}{\textbf{MeanADE (m)} $\downarrow$}
    & \multicolumn{4}{c}{\textbf{MeanFDE (m)} $\downarrow$}
    & \multicolumn{1}{c}{\shortstack{\textbf{Maneuver--motion}\\\textbf{alignment (\%)} $\uparrow$}} \\
    \cmidrule(lr){2-5}
    \cmidrule(lr){6-9}
    \cmidrule(l){10-10}
    \textbf{Model}
    & $1.0\,$s & $3.0\,$s & $5.0\,$s & $6.4\,$s
    & $1.0\,$s & $3.0\,$s & $5.0\,$s & $6.4\,$s & \\
    \midrule
    VaVAM~\cite{bartoccioni2025vavim}
    & 2.272 & 4.844 & -- & --
    & 2.919 & 8.009 & -- & -- & -- \\
    SimWAM~\cite{zhao2026simwam}
    & 0.109 & 0.426 & -- & --
    & 0.176 & 1.180 & -- & -- & -- \\
    Qwen-Drive~\cite{zhou2026qwendrive}
    & 0.127 & 0.596 & 1.601 & --
    & 0.172 & 1.647 & 4.129 & -- & -- \\
    AutoVLA~\cite{autovla}
    & 1.228 & 3.607 & 6.826 & --
    & 1.690 & 7.036 & 14.756 & -- & -- \\
    DriveWAM~\cite{shi2026drivewam}
    & 0.086 & 0.526 & 1.448 & --
    & 0.177 & 1.595 & 3.195 & -- & -- \\
    Alpamayo 1.5~\cite{alpamayo15}
    & 0.050 & 0.425 & 1.130 & 1.792
    & 0.129 & 1.213 & 3.193 & 5.056 & -- \\
    \midrule
    CoMeT-VLA w/o RL
    & 0.049 & 0.405 & 1.070 & 1.689
    & 0.127 & 1.148 & 3.023 & 4.692 & 57.8 \\
    \textbf{CoMeT-VLA}
    & \textbf{0.048} & \textbf{0.391}
    & \textbf{1.025} & \textbf{1.615}
    & \textbf{0.123} & \textbf{1.103}
    & \textbf{2.891} & \textbf{4.472}
    & \textbf{63.5} \\
    \bottomrule
    \end{tabular*}
    }
    \end{table*}

        \begin{figure*}[t]
        \centering
        \includegraphics[width=0.9\textwidth]{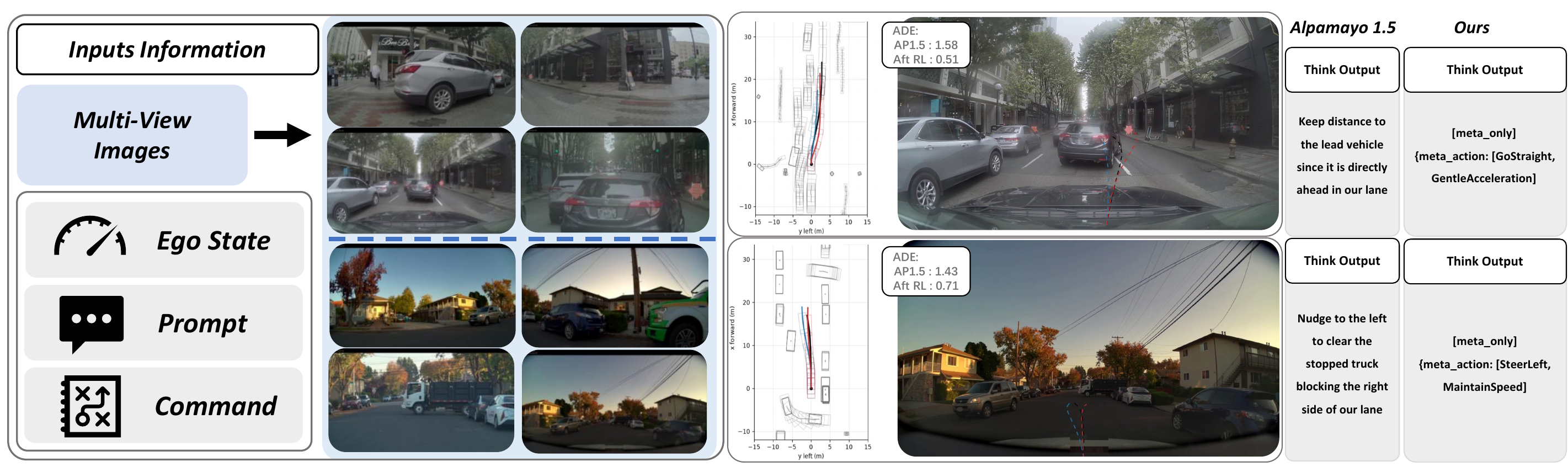}
        \caption{
        Qualitative comparison of open-loop trajectory results on PAI.
        }
        \label{fig:openloop_examples}
      \end{figure*}

    

    \paragraph{Maneuver--motion consistency.}
    We compare the declared lateral maneuver
    $a(y_i)$ with the trajectory-derived maneuver
    $d(\tau_{i,m})$. Following
    WorkDrive~\cite{workdrive}, we characterize
    lateral motion using a normalized signed
    turning measure:
    \begin{equation}
        \bar{\kappa}_{i,m}
        =
        \frac{1}{T-2}
        \sum_{t=1}^{T-2}
        \frac{
            \mathbf{v}_{i,m,t}
            \times
            \mathbf{v}_{i,m,t+1}
        }{
            \|\mathbf{v}_{i,m,t}\|_2
            \|\mathbf{v}_{i,m,t+1}\|_2
        },
        \label{eq:trajectory_curvature}
    \end{equation}
    where
    $\mathbf{v}_{i,m,t}
    =\tau_{i,m,t+1}^{xy}-\tau_{i,m,t}^{xy}$
    denotes the displacement between consecutive
    waypoints, and $\times$ is the scalar cross
    product in two dimensions. The resulting
    score is mapped to five lateral maneuver
    categories using fixed thresholds.
    
    Following the graded consistency criterion
    in WorkDrive~\cite{workdrive}, we assign
    $c_{i,m}=1$ for an exact match between
    declared and trajectory-derived maneuvers,
    $c_{i,m}=0.5$ for matching steering directions
    with different intensities, and $c_{i,m}=0$
    otherwise. The candidate-level alignment
    term is
    \begin{equation}
        r_i^{\mathrm{align}}
        =
        0.2\left(
            \frac{1}{M}
            \sum_{m=1}^{M}c_{i,m}
            -1
        \right).
        \label{eq:reward_alignment}
    \end{equation}
    This term penalizes inconsistencies between
    declared intent and generated motion.

    \paragraph{Composite candidate reward.}
    The four components are combined into a single bounded reward:
    \begin{equation}
        \widehat R_i=\operatorname{clip}\left(
        r_i^{\rm acc}-p_i^{\rm col}
        +r_i^{\rm spd}+r_i^{\rm align},
        -1,1
        \right).
        \label{eq:candidate_reward}
    \end{equation}
    Each candidate receives one reward after aggregating its trajectory statistics. The resulting rewards are used for within-context relative policy optimization in Sec.~\ref{sec:relative_optimization}.

    \begin{figure*}[t]
        \centering
        \includegraphics[
            width=0.9\textwidth
        ]{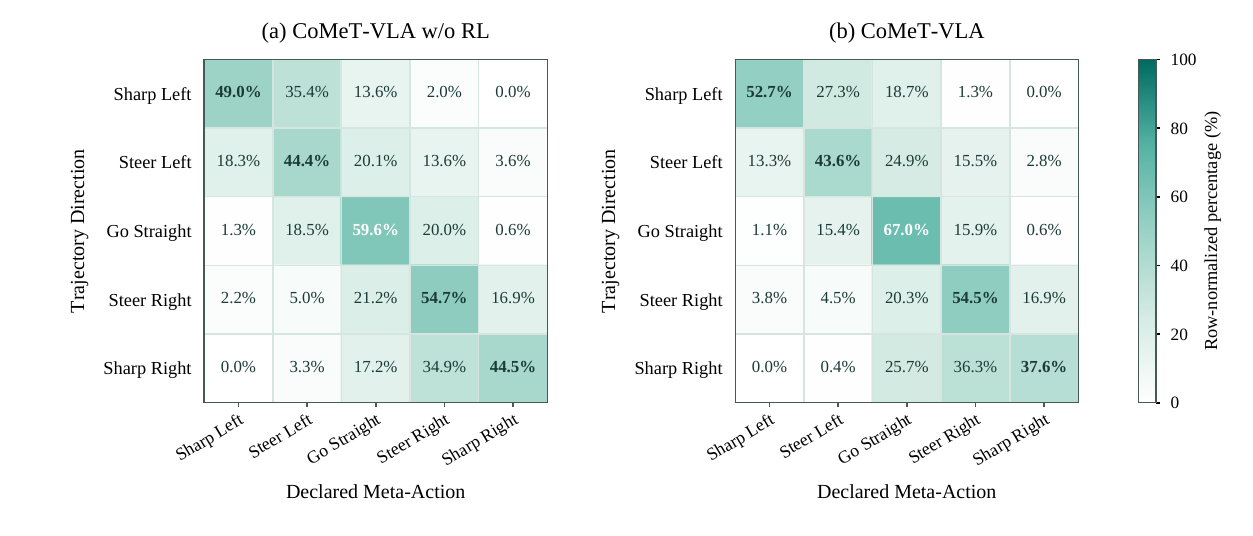}
        \caption{
        Maneuver--motion consistency on the PAI evaluation set.
        (a) CoMeT-VLA w/o RL and (b) CoMeT-VLA.
        Matrices show row-normalized percentages,
        with trajectory-derived directions in rows
        and declared lateral maneuvers in columns.
        }
        \label{fig:cot_confusion}
      \end{figure*}

    \subsection{Relative Language-Policy Optimization}
    \label{sec:relative_optimization}
    
    The candidate-level rewards $\{\widehat R_i\}_{i=1}^{K}$ are converted into group-normalized advantages within each driving context:
    \begin{equation}
        A_i =
        \frac{\widehat R_i-\mu_R}{\sigma_R+\varepsilon},
        \qquad
        \mu_R=\frac{1}{K}\sum_{j=1}^{K}\widehat R_j,
        \label{eq:relative_advantage}
    \end{equation}
    where $\sigma_R$ denotes the reward standard deviation and $\varepsilon$ ensures numerical stability. This formulation provides relative feedback across language candidates without requiring a learned value function~\cite{deepseekmath}.
    
    Each advantage is assigned to the corresponding complete language response $y_i=(t_{i,1},\ldots,t_{i,L_i})$. The token-level importance ratio is defined as
    \begin{equation}
        r_{i,j}(\theta)=
        \frac{
            \pi_\theta(t_{i,j}\mid x,t_{i,<j})
        }{
            \pi_{\rm old}(t_{i,j}\mid x,t_{i,<j})
        },
        \label{eq:local_ratio}
    \end{equation}
    where $\pi_{\rm old}$ denotes the fixed policy used to compute the rollout probabilities.
    
    The upstream language policy is optimized with a clipped group-relative objective:

\begin{equation}
\begin{aligned}
\mathcal L_{\rm policy}(\theta)
&= -\frac{1}{K}\sum_{i=1}^{K}
   \frac{1}{L_i}\sum_{j=1}^{L_i}
   \ell_{i,j}(\theta),\\
\ell_{i,j}(\theta)
&= \min\bigl(
   r_{i,j}(\theta)A_i,\,
   \bar r_{i,j}(\theta)A_i
   \bigr),\\
\bar r_{i,j}(\theta)
&= \operatorname{clip}\bigl(
   r_{i,j}(\theta),
   1-\epsilon_c,1+\epsilon_c
   \bigr).
\end{aligned}
\label{eq:language_surrogate}
\end{equation}

    where $\epsilon_c$ controls the clipping range. KL regularization is further applied against a periodically updated reference policy:
    \begin{equation}
        \mathcal L_{\rm total}(\theta)
        =
        \mathcal L_{\rm policy}(\theta)
        +
        \beta\mathcal L_{\rm KL}
        (\pi_\theta,\pi_{\rm ref}).
        \label{eq:total_policy_loss}
    \end{equation}
    
    The clipped objective constrains policy updates, while KL regularization limits divergence from the reference policy. Trajectory-derived advantages update only the upstream VLM, with the flow-matching decoder remaining frozen throughout post-training.

    \section{Experiments}
    \label{sec:experiments}

\subsection{Evaluation Setup}
\label{sec:eval_setup}

\paragraph{Datasets and protocols.}
Open-loop trajectory prediction is evaluated on 840 held-out clips from PAI~\cite{physicalaiav}, with no overlap with the SFT or RL training data. Closed-loop driving is evaluated in AlpaSim~\cite{alpasim} using NuRec 26.04 reconstructed scenes. All external baselines are reproduced using publicly released models and evaluated under the same benchmark-specific protocols and evaluation settings. AlpaSim is used exclusively for closed-loop evaluation, rather than RL training. Our model is trained on Huawei Ascend 910B NPUs.

\paragraph{Baselines and metrics.}
Our method is compared with the released Alpamayo 1.5 checkpoint~\cite{alpamayo15} and other open-source driving models. An ablation without RL post-training, denoted as CoMeT-VLA w/o RL, is included to examine the contribution of trajectory-feedback refinement. Open-loop performance is measured using MeanADE and MeanFDE across multiple prediction horizons. Closed-loop evaluation reports scene score, pass rate, driving progress, road compliance, collision-related metrics, and trajectory deviation. Maneuver--motion consistency is evaluated on the same held-out PAI clips, while inference latency is measured under identical hardware and inference settings.

\subsection{Open-Loop Trajectory Prediction on PAI}
\label{sec:openloop}

Table~\ref{tab:planning_main} presents the open-loop trajectory prediction results on PAI under a unified evaluation protocol. Our method achieves the lowest MeanADE and MeanFDE among the reported results at each evaluated prediction horizon. Compared with the released Alpamayo 1.5, the improvements become particularly pronounced at longer horizons. At 6.4\,s, CoMeT-VLA reduces MeanADE from 1.792\,m to 1.615\,m and MeanFDE from 5.056\,m to 4.472\,m, demonstrating improved long-horizon trajectory prediction.

The CoMeT-VLA w/o RL ablation further highlights the contribution of trajectory-feedback post-training. The full model reduces MeanADE by approximately 2.0--4.4\% and MeanFDE by 3.1--4.7\% across the evaluated horizons relative to its SFT initialization. These improvements are achieved by refining the upstream language policy while keeping the flow-matching decoder frozen during RL. Representative trajectory predictions are illustrated in Fig.~\ref{fig:openloop_examples}.
    
        \begin{table*}[t]
        \centering
        \caption{
        Closed-loop driving performance on AlpaSim.
        Arrows indicate the preferred direction.
        For the three highlighted metrics (Scene Score, Passed,
        Progress Score), bold and blue
        underlining indicate the best and second-best results. 
        All baseline results are obtained by evaluating
        publicly released model checkpoints under the
        same AlpaSim benchmark protocol.
        }
        \label{tab:closedloop_main}
        \vspace{3pt}
        {\footnotesize
        \newcommand{\secondbest}[1]{\textcolor{cvprblue}{\underline{#1}}}
        \setlength{\tabcolsep}{3.3pt}
        \renewcommand{\arraystretch}{1.16}
        
        \begin{tabular*}{0.9\textwidth}
        {@{\extracolsep{\fill}}lccccccccc@{}}
        \toprule
        Model
        & \shortstack{\textbf{Scene}\\\textbf{score} $\uparrow$}
        & \shortstack{\textbf{Passed}\\(\%) $\uparrow$}
        & \shortstack{\textbf{Progress}\\\textbf{score} $\uparrow$}
        & \shortstack{Mean\\ progress $\uparrow$}
        & \shortstack{Off-road\\(\%) $\downarrow$}
        & \shortstack{Lat. corridor\\exit (\%) $\downarrow$}
        & \shortstack{At-fault any.\\(\%) $\downarrow$}
        & \shortstack{At-fault col.\\(\%) $\downarrow$}
        & \shortstack{Median GT dev.\\(m) $\downarrow$} \\
        \midrule
        
        AutoVLA~\cite{autovla}
        & 0.277 & 51.9 & 0.482 & 0.401
        & 20.5 & 10.8 & 46.5 & 17.2 & 1.44 \\
        
        Qwen-Drive~\cite{zhou2026qwendrive}
        & 0.159 & 28.8 & 0.546 & 0.457
        & 24.3 & 30.8 & 32.4 & 17.4 & 2.41 \\
        
        VaVAM~\cite{bartoccioni2025vavim}
        & 0.200 & 28.8 & 0.570 & 0.488
        & 26.3 & 32.1 & 34.1 & 20.4 & 2.56 \\
        
        DriveWAM~\cite{shi2026drivewam}
        & 0.022 & 10.5 & 0.298 & 0.242
        & 35.5 & 39.4 & 28.1 & 17.9 & 3.20 \\
        
        SimWAM~\cite{zhao2026simwam}
        & 0.179 & \textbf{95.0} & 0.187 & 0.150
        & 2.9 & 0.1 & 58.6 & 2.0 & 0.05 \\

        Alpamayo 1.5~\cite{alpamayo15}
        & 0.456 & 50.1 & \textbf{0.739} & 0.666
        & 22.6 & 22.6 & 27.6 & 5.0 & 2.62 \\
        
        \midrule

        CoMeT-VLA w/o RL
        & \secondbest{0.476}
        & \secondbest{63.9}
        & 0.678
        & 0.596 & 14.1 & 16.6 & 20.7 & 6.8 & 1.07 \\
        
        CoMeT-VLA
        & \textbf{0.485}
        & 59.2
        & \secondbest{0.718}
        & 0.639 & 15.2 & 18.1 & 23.1 & 7.9 & 1.28 \\
        
        \bottomrule
        \end{tabular*}
        }
        \end{table*}

    \begin{figure*}[t]
        \centering
        \includegraphics[
            width=0.82\textwidth
        ]{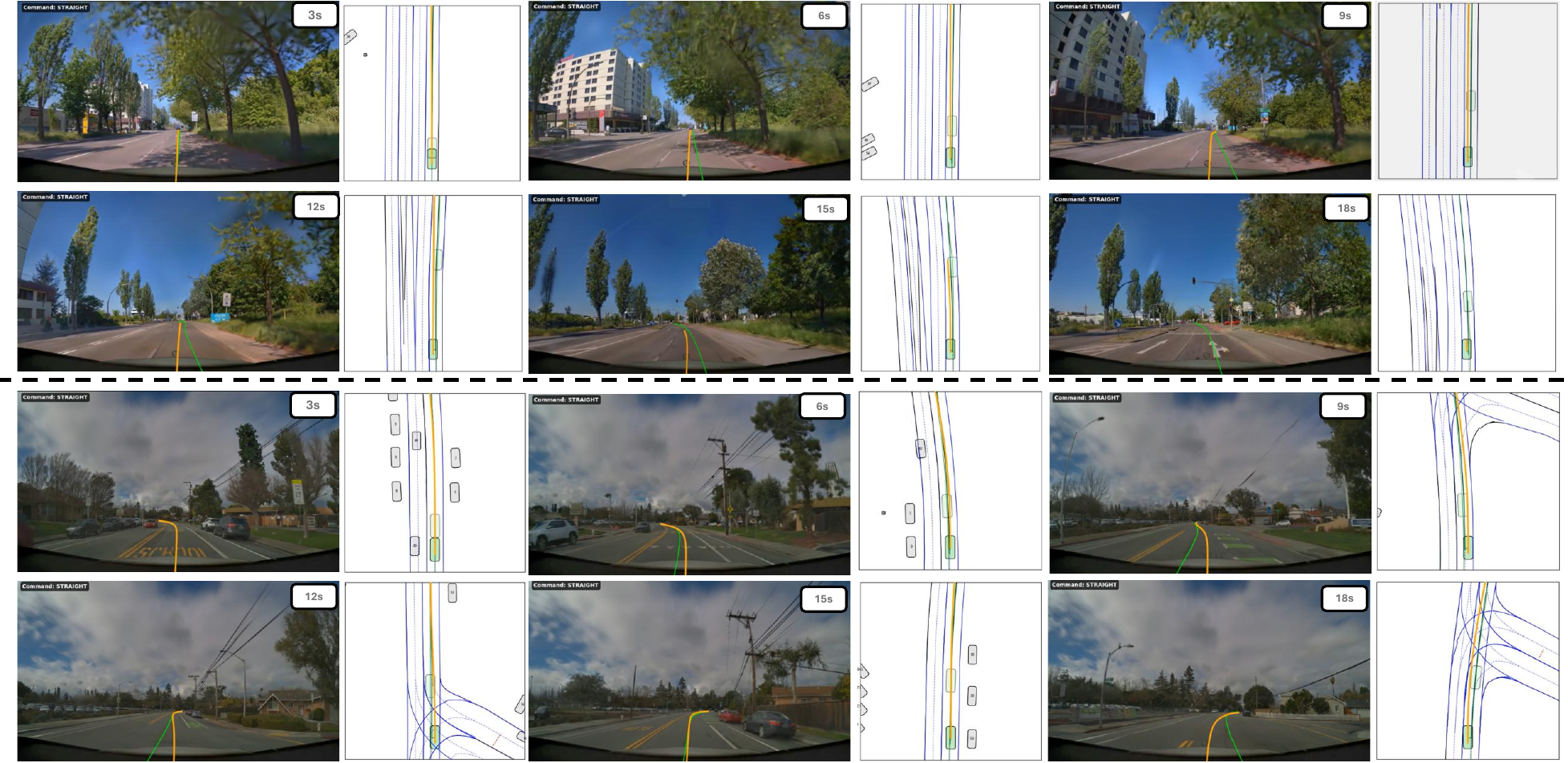}
        \caption{
        Representative closed-loop driving rollouts on
        AlpaSim using NuRec reconstructed scenes.
        }
        \label{fig:closedloop_examples}
      \end{figure*}

    \label{sec:alignment}
    
    We compare each lateral maneuver with its trajectory-derived direction to assess whether the language interface remains motion-consistent.
    
    Let $C_{ab}^{(v)}$ denote the number of valid examples for model $v$ in which the trajectory-derived direction is classified as $a$ and the declared maneuver as $b$. We define the exact maneuver--motion consistency rate as
    \begin{equation}
        \operatorname{Align}^{(v)}
        =
        100\,
        \frac{\sum_a C_{aa}^{(v)}}
        {\sum_{a,b}C_{ab}^{(v)}}.
        \label{eq:alignment}
    \end{equation}
    The metric considers examples with valid maneuver and trajectory-direction classifications. Unlike the training-time consistency reward in Eq.~\ref{eq:reward_alignment}, which assigns partial credit to related directional categories, this evaluation requires an exact match. Table~\ref{tab:planning_main} reports 57.8\% alignment for CoMeT-VLA w/o RL and 63.5\% for CoMeT-VLA.

\subsection{Closed-Loop Driving Evaluation on AlpaSim}
\label{sec:closedloop}

Table~\ref{tab:closedloop_main} summarizes closed-loop performance under the unified AlpaSim evaluation protocol. CoMeT-VLA achieves the highest scene score among the evaluated models. Compared with Alpamayo 1.5, it improves scene score from 0.456 to 0.485 and pass rate from 50.1\% to 59.2\%. Off-road events decrease from 22.6\% to 15.2\%, lateral-corridor exits from 22.6\% to 18.1\%, and median GT deviation from 2.62\,m to 1.28\,m. At-fault-any events also decrease, although at-fault collisions increase from 5.0\% to 7.9\%. These results indicate improved road adherence and overall scene-level performance, with different outcomes across individual safety metrics.

    \begin{equation}
    \begin{aligned}
    s_{\mathrm{scene}}
    &=
    \mathbb{I}_{\mathrm{no\text{-}fault}}
    \mathbb{I}_{\mathrm{onroad}}
    \mathbb{I}_{\mathrm{in\text{-}corridor}}
    \cdot p, \\
    p
    &=
    \min\left(
    \frac{\operatorname{clip}(q,0,1)}{0.8},
    1
    \right),
    \end{aligned}
    \label{eq:scene_score}
    \end{equation}
    where $q$ denotes relative driving progress and $p$ is the normalized progress score. The scene score is aggregated across evaluated rollouts and scenes.

\paragraph{Understanding closed-loop performance.}
Scene score captures progress under driving validity constraints, providing a complementary perspective to the binary pass rate. For instance, SimWAM achieves a 95.0\% pass rate but substantially lower scene and progress scores, illustrating that successful constraint satisfaction alone does not guarantee effective driving progress. Although Alpamayo 1.5 achieves a higher progress
score, CoMeT-VLA obtains a higher scene score, indicating that stronger progress alone does not necessarily translate into better overall scene-level performance.

\paragraph{Effect of trajectory-feedback post-training.}
The CoMeT-VLA w/o RL ablation provides further insight into the effect of trajectory feedback. Adding RL improves scene score from 0.476 to 0.485 and progress score from 0.678 to 0.718, while pass rate decreases from 63.9\% to 59.2\% and the at-fault collision rate increases from 6.8\% to 7.9\%. The improvement in progress-related metrics, together with these safety trade-offs, indicates that post-training changes how the policy balances driving progress and safety constraints. Representative closed-loop trajectories are illustrated in Fig.~\ref{fig:closedloop_examples}.

\subsection{Language Decision Behavior}
\label{sec:language_behavior}

\paragraph{Maneuver--motion consistency.}
To assess the consistency between language decisions and generated trajectories, we measure the consistency between declared lateral maneuvers and trajectory-derived motion directions. Unlike the graded consistency reward used during training, this metric requires an exact category match. As shown in Table~\ref{tab:planning_main}, CoMeT-VLA achieves an alignment rate of 63.5\%, compared with 57.8\% for CoMeT-VLA w/o RL, an improvement of 5.7 percentage points on the shared held-out PAI evaluation set. The corresponding confusion matrices in Fig.~\ref{fig:cot_confusion} further illustrate the changes in maneuver–motion consistency across directional categories.

\paragraph{Compact driving decisions.}
Although the SFT-initialized policy supports three
levels of language detail, the final CoMeT-VLA policy
produces Meta-only decisions for all evaluated PAI
results. Rather than explicitly rewarding shorter
outputs, trajectory-feedback post-training evaluates
language decisions through their induced motion.
The resulting preference for concise maneuver-level
expressions, together with improved trajectory
prediction, suggests that effective driving decisions
need not rely on extensive explanations.

\paragraph{Inference efficiency.}
The compact decision behavior is accompanied by substantial inference acceleration. Average end-to-end latency decreases from 16.4\,s for CoMeT-VLA w/o RL to 3.6\,s for CoMeT-VLA, corresponding to a $4.56\times$ speedup. The final model is also slightly faster than the released Alpamayo 1.5 (4.1\,s). All measurements include visual encoding, language generation, and trajectory decoding under identical hardware and inference settings. These results highlight the practical efficiency of the learned compact decision interface alongside improved trajectory prediction.


\section{Discussion and Limitations}

\paragraph{Trajectory feedback for compact driving decisions.}
After trajectory-feedback post-training, CoMeT-VLA produces Meta-only decisions for all evaluated PAI samples, despite being trained with three levels of linguistic granularity. This demonstrates that trajectory feedback can guide the policy toward compact driving decisions without explicitly penalizing response length. This behavior may be enabled by the conditioning representations received by the frozen trajectory decoder, which preserve scene information beyond what is explicitly expressed in text. Thus, the Meta-action conveys the essential driving intent, while richer perceptual information remains available through the VLM conditioning representations.

\paragraph{Behavioral effects of trajectory feedback.}
Trajectory-feedback post-training influences both language decisions and driving behavior. Relative to the w/o RL variant, trajectory-feedback post-training improves open-loop prediction and raises closed-loop scene and progress scores. Meanwhile, the pass-rate and safety trade-offs observed relative to the w/o RL variant highlight the importance of balancing motion accuracy, driving progress, and safety constraints in reward design.

\paragraph{Limitations.}
Several limitations remain. First, the contributions of linguistic content and internal conditioning representations to trajectory generation remain unclear. Second, the individual contributions of the four reward components have not been isolated. Third, the trade-offs between driving progress and safety indicate that the current reward does not fully capture closed-loop driving requirements. Future work will investigate these factors and develop more comprehensive trajectory-feedback objectives.

\section{Conclusion}

We present CoMeT-VLA, an offline trajectory-feedback post-training framework that optimizes the language policy of a driving VLA while keeping its flow-matching trajectory decoder frozen. By evaluating language candidates through motion quality and maneuver--motion consistency, CoMeT-VLA uses downstream trajectory outcomes to guide language-policy optimization. Experiments on PAI demonstrate improved open-loop trajectory prediction, while AlpaSim evaluations show improved scene-level performance, accompanied by trade-offs in driving progress and safety-related metrics. Notably, the post-trained policy produces Meta-only decisions without explicit length regularization, achieving substantially lower inference latency. These results demonstrate the potential of trajectory feedback to refine driving-language decisions according to the quality of their resulting motion and their consistency with the stated maneuver intent.

    \clearpage
    \section*{LLM Usage Statement}
    DeepSeek assisted with reference checking, prose revision, discussion organization, preparation of the schematic motivation figure, and LaTeX layout. This assistance did not generate experimental measurements. The authors remain responsible for verifying the scientific claims, references, figures, and final submission.
    {\small
    
    \bibliographystyle{ieeenat_fullname}
    \bibliography{1103-v4-refs}
    }
    
    \end{document}